\documentclass[conference]{IEEEtran}
\IEEEoverridecommandlockouts
\usepackage{url}
\usepackage{cite}
\usepackage{amsmath,amssymb,amsfonts}
\usepackage{algorithmic}
\usepackage{graphicx}
\usepackage{textcomp}
\usepackage{xcolor}
\usepackage{booktabs}
\usepackage{array}
\usepackage{comment}
\relax

\newcolumntype{L}[1]{>{\raggedright\arraybackslash}p{#1}}

\def\BibTeX{{\rm B\kern-.05em{\sc i\kern-.025em b}\kern-.08em
    T\kern-.1667em\lower.7ex\hbox{E}\kern-.125emX}}
\begin{document}

\title{Bit Flips in Edge AI: Effects of Quantization, Kernels, and Accelerators on Neural Network Fault Behavior

\author{
\IEEEauthorblockN{1\textsuperscript{st} Reem Shehayib}
\IEEEauthorblockA{\textit{Computer Science and Engineering} \\
\textit{University of Notre Dame}\\
Notre Dame, IN, USA \\
0009-0000-0443-8112}
\and
\IEEEauthorblockN{2\textsuperscript{nd} Xianling Mu}
\IEEEauthorblockA{\textit{Math. Institute and Dep. of Statistics} \\
\textit{University of Oxford}\\
Oxford, UK\\
0009-0008-4032-695X}
\and
\IEEEauthorblockN{3\textsuperscript{rd} Peter Kogge}
\IEEEauthorblockA{\textit{Computer Science and Engineering} \\
\textit{University of Notre Dame}\\
Notre Dame, IN, USA\\
0000-0002-3329-547X}
}
}

\maketitle

\begin{abstract}
While we have decades of experience with making conventional computing ``fault-tolerant'', the same is not true of our growing use of AI-based applications where, by their very nature, the results are ``probabilistic''. Thus, this paper asks which deployment choices determine how a neural network fails under hardware faults, especially for embedded and edge uses. 
We use a methodical process to inject bit flips into the stored parameters of MobileNetV2 and ResNet-18, trained on HiRISE Mars imagery, as deployed on four platforms: an x86 CPU, an Arm CPU (Raspberry Pi 5), an NVIDIA GPU (TensorRT), and a Hailo-8 dataflow NPU. Outcomes show that the type and severity of ``errors'' are a strong function of where the fault occurred and what kind of object it affected. 
Number representation, toolchain, and kernel algorithm all shape how faults become errors, while the processor’s instruction set does not. For example, TensorRT’s Winograd kernels double ResNet-18’s severe-fault rate in FP32.
We also show that how faults are sampled can reverse conclusions, and we explain this with an analytical model whose predictions our experiments confirm and that applies to other systems. Together, these results represent a start in the development of best practices for the design of robust, dependable AI systems.
\end{abstract}


\section{Introduction}\label{sec:intro}
The explosive growth of AI-based applications is rapidly making them an integral part of every day life, and thus our ability to rely on their dependability is of growing importance. 
Significant prior work (as discussed in Section \ref{sec:litrev}) studies individual fault mechanisms,  their (partial) effects on a neural net's accuracy, and in some cases how to introduce some fault tolerance. For example, the consensus that INT8 models are more robust to memory faults holds per bit of memory, but it rests on studies that inject faults only into weights.  INT8 models also contain 32-bit integer biases, which turn out to be the most fragile parameters in the model.

In particular, we look to methodologically answer questions about faults in neural networks:

\begin{itemize}
\item How do architecture and number format interact in terms of fault severity?
\item Does the processor’s instruction set matter?
\item Does the runtime’s kernel algorithm matter?
\item What changes on a dedicated accelerator?
\end{itemize}

Our emphasis is on systems where resources to protect against faults are perhaps most limited, namely edge systems where real-time performance is essential. Our baseline applications are thus space-related, where radiation-induced faults would not be unexpected.
Previous studies of outer space lightweight models for such platforms compare edge devices and number formats on latency, accuracy, and energy, but assume the deployed model computes correctly \cite{AIS}. 

Whether the same deployment choices also change how a model fails under radiation-induced faults remains open. To do this, we spend time defining a variety of targeted metrics and develop a methodology that varies neural net models, platforms, and deployment routines in an organized fashion.

In overview, our key results address faults that affect objects of different numeric formats, with insight into how those objects are used in a neural net: in INT8 models, the 32-bit biases are a small share of the stored bits yet cause most severe faults. We also find that the type of a layer within a neural net can greatly affect the impact of even a single fault within that layer, and that the kernel algorithm a runtime selects can double the severe-fault rate, while the processor's instruction set does not matter. For at least some neural accelerator processors, there is a significant interaction between model structure and the accelerator's architecture. Finally, how faults are sampled can reverse conclusions, and we model why. To our knowledge, this is the first study to replay identical faults across CPU, GPU, and NPU deployments of the same models, and the first to inject faults into the stored weights of a dataflow neural accelerator.

In organization, Section \ref{sec:litrev} reviews prior literature on the subject. 
Section \ref{sec:arch-comparison} summarizes the datasets, models, platforms, and deployment used in our experiments. 
Section \ref{sec:methodology} discusses the metrics and methodologies we used in the analysis.
Section \ref{sec:results} presents the results. Section \ref{sec:discussion} discusses their significance.
Section \ref{sec:conclusion} concludes.
\section{Literature Review}\label{sec:litrev}
This section discusses relevant background information.
\subsection{Fault Injection in DNNs}
The major type of faults assumed in this study is SDCs (faults that are not caught by hardware fault detection mechanisms). Prior literature discusses multiple ways in which such faults have been modelled as injected into different systems. 

 \cite{litrev:DNN-accelerators-NVIDIA} injects transient faults into the datapath latches and buffers of a simulated DNN accelerator. Only faults in high-order bits cause SDCs (exponent bits in floating point, integer bits in fixed point). Data types with excess dynamic range seem more vulnerable while normalization (LRN) layers reduce SDCs. In relation to this paper, our ``golden SDC'' equals their SDC-1, and our bit-position results (FP32 bit 30; high INT32 bias bits) agree with their range argument.

 \cite{litrev:Libano-FPGAs} injects faults into the configuration bits of an FPGA running an MNIST CNN, comparing FP32 weights with binarized convolution weights. The binarized design is 39\% less sensitive to radiation, but the share of critical errors (misclassifications) rises by 12 points. Their work, however, does not include an in-depth analysis of the bit-level cause.

 \cite{litrev:GUTIERREZZABALLA2024103242} models single and multiple bit flips in stored parameters (weights, biases, batch-norm parameters in both FP32 and INT8) of a U-Netstyle segmentation network.
 They show pruning makes remaining parameters more sensitive, and propose a zero-overhead exponent-shift protection.

\cite{litrev:Vinck} built a fault-injection mechanism where they simulate bit-flips within a quantized PyTorch computation graph followed by a fault-aware training methodology to improve the DNNs’ robustness independent of the hardware. Their faults were designed to be transient and to reset at each forward pass. Nevertheless, their fault injections show that faults targeting the 32-bit bias/accumulator were more damaging than those targeting the 8-bit modules. 

\cite{litrev:breier2026} inject faults into model weights held in an external SRAM chip (inference on a GPU via ONNX Runtime). After even one fault they find FP models fall to near-random accuracy; INT8 keeps substantially more accuracy.

In summary, effects of faults seem consistent with ours, but above studies are limited to a single platform, and  there are no checks whether FP32 vs. INT8 conclusion is also valid in a change of sampling scheme or deployment stack.

\subsection{Fault-injection Tools (and where faults are injected)}

PyTorchFI \cite{litrev:PyTorchFI} is a tool that allows runtime perturbation of weights or neurons in PyTorch models through a small API. 
TensorFI 2 \cite{litrev:TensorFI2}  injects into Keras layer states (weights, biases; static, before inference) and layer outputs (dynamic, during inference), with fault types of zeros, random values, bit flips.  
MicroFI \cite{litrev:MicroFI} is a fault injection tool built on top of TFLite (C/C++) that injects faults into both memory and CPU registers in real-time inference of a deep neural network (DNN) on microcontrollers. Their focus is on transient in-execution fault upsets, having a different approach than our proposed work, as we model persistent faults in stored weight memory. 
NVBitFI \cite{litrev:NVBitFI} provides a dynamic, selective instrumentation of GPU programs for fault injection without source code.  The difference from this paper is that NVBitFI targets computation (instructions, registers), not stored weights that stay corrupted.
Esposito \cite{litrev:Esposito} implements permanent stuck-at faults in DNN inference on NVIDIA GPUs, injected at application level.
Work by \cite{litrev:Gongye} flips single bits in the saved model file of quantized DNNs, covering not only weights but also code, configuration, and scaling factors, and runs the modified models on real hardware an AMD-Xilinx DPU (FPGA accelerator) and PyTorch TorchScript models on an Intel CPU. The difference is that they look for single critical bits across the whole file on two platforms. We measure severe-fault rates over many faults in weights and biases, and compare platforms using identical faults.

The major difference of these from our work is  that the above tools inject faults into the framework’s representation (FP32 graph
or Keras tensors), not into the format each platform stores after compilation, while we inject into the deployed format of each platform (TFLite flatbuffer, TensorRT engine via refit, Hailo-8 compiled program) and replay identical faults across platforms.

\subsection{Number formats, kernel algorithms, and accelerators}

An important consideration to maintain generality is to consider all the numeric formats, kernel algorithms, and oddities of novel accelerators.

A variety of works \cite{litrev:DNN-accelerators-NVIDIA, litrev:GUTIERREZZABALLA2024103242, litrev:Vinck,litrev:breier2026} show that the range and width of a format decide which bits are critical, and that 32-bit biases/accumulators are the weak point of integer pipelines. We observe the same for TFLite INT8, but not for TensorRT INT8, which stores biases as FP32.
Then\cite{litrev:xue-wino-2022} extended in \cite{litrev:xue-wino-2023} studies bit flips injected into the results of multiplications and additions (operation level), in fixed-point INT8/INT16 arithmetic. Results indicate Winograd networks reach up to 35\% higher accuracy than standard convolution under the same faults, and multiplications are more vulnerable than additions, which they exploit for selective TMR and voltage scaling. Our work provides a contrast, not a contradiction. For stored FP32 weight faults, Winograd doubles the severe-fault rate of ResNet-18 (2.68\% vs.\ 1.30\%), so the conclusion about a kernel algorithm depends on the fault model.
    
In terms of NPUs, \cite{litrev:Wachirathama2026} measure INT8 quantization error of an anomaly-localization model on a physical Hailo-8: it depends on the compiler's optimization level, and at level 0 MobileNetV2's features are about $3\times$ less faithful to FP32 than those of residual networks. This is consistent with our finding that the Hailo-8 handles MobileNetV2 worse than ResNet-18; we use level 2 for both models.

\subsection{Evaluation Methodology}

In terms of sampling, \cite{litrev:statistical_fault_injection} size fault campaigns for a target margin and confidence, while \cite{litrev:ruospo-cnn-fault} show that network-wise sampling is unreliable when layers differ and sample per layer and bit, and \cite{litrev:TreeFI} further stratify by the corrupted value. 
In relation to our work, they stratify to estimate a single rate precisely; we show that tensor-uniform and bit-uniform sampling estimate different quantities, related by the covariance between tensor size and vulnerability, which can reverse the FP32 vs. INT8 conclusion.

In terms of analytical models, \cite{litrev:Huang} and \cite{litrev:DeepVigor} model error propagation to estimate accuracy or vulnerability factors. Where \cite{litrev:GUTIERREZZABALLA2024103242, litrev:Vinck} observe that high bias bits are critical, we predict which ones. 
For each output channel, we compute a bit position $k^*$ from the scales stored in the model file: flipping any bias at or above $k^*$ is large enough to push the channel's output to its limit (Section \ref{subsec:results-CPU-baseline}).

For metrics, \textit{SDC-1}~\cite{litrev:DNN-accelerators-NVIDIA} and \textit{ top-1 criticality}~\cite{litrev:ruospo-cnn-fault} use fixed criteria; we tie the severity threshold to the resolution of the evaluation set.

In summary, no prior work relates the two sampling modes, predicts critical bias bits from the deployed model, replays identical faults across platforms, or ties the threshold to the evaluation set's resolution to the degree this paper does. In addition, this paper shows that the evaluation choices themselves (sampling, injection format, threshold) can reverse  conclusions, and gives a method to control for them.

\section{Systems Under Study}\label{sec:arch-comparison}

This section discusses the datasets, neural net models, platforms, and deployment routines used in our experiments. 

\subsection{Datasets and Models}
\begin{figure}[!htb]
\centering
\begin{minipage}{0.32\linewidth}
    \centering
    \includegraphics[width=\linewidth,height=\linewidth,keepaspectratio]{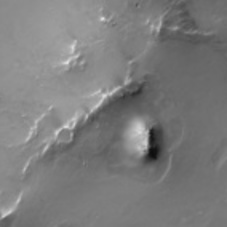}
\end{minipage}
\hfill
\begin{minipage}{0.32\linewidth}
    \centering
    \includegraphics[width=\linewidth,height=\linewidth,keepaspectratio]{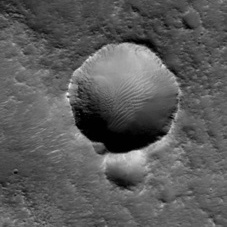}
\end{minipage}
\hfill
\begin{minipage}{0.32\linewidth}
    \centering
    \includegraphics[width=\linewidth,height=\linewidth,keepaspectratio]{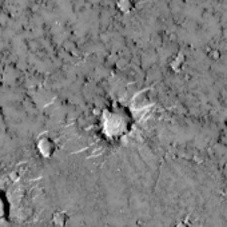}
\end{minipage}

\caption{Three Sample Images from the HiRISE Dataset \cite{NASA_2025_dataset}}
\label{fig:HiRISE-samples}
\end{figure}

Outer space applications include landmark feature classification, especially from pictures taken by mission-specific orbiters. Hence, given the nature of our research, we trained our models on the NASA HiRISE dataset \cite{NASA_2025_dataset} to classify Mars landmarks into one of the 8 defined classes. The images are 227$\times$227 grayscale cropped and resized to 224$\times$224. Onboard classification in space is exposed to radiation-induced memory faults, which makes this a representative workload. The dataset contains 7,495 images in 8 classes, split 70/10/20 into training, validation, and test sets. The test set is 1,499 images, 83\% from the ``other" class. Because the classes are imbalanced, we weight the training loss by class (Dynamic Class Weighting) and report per-class (macro) accuracy. Samples from the dataset can be found in Figure \ref{fig:HiRISE-samples}.

We trained this dataset on two models, MobileNetV2 and ResNet-18, distinguished by their contrasting architectures. As detailed in Table \ref{tab:model-comp}, MobileNetV2 is lightweight and built for mobile and edge devices, having depthwise and 1×1 convolutions. In addition, its activations are capped by ReLU6, and some layers carry a residual add with nothing after it, i.e., a linear bottleneck. On the other hand, the ResNet-18 model has a standard 3×3-convolution network, ReLU with no cap, in addition to a ReLU after each residual add. These differences determine how far a corrupted value can travel: ReLU6 clips an activation at 6, a linear bottleneck passes a corrupted value into the residual path unchanged, and ReLU removes negative values but lets large positive ones through.

For training, both models start from ImageNet-pretrained weights and are fine-tuned on HiRISE in a similar fashion of two phases, so that differences in fault behavior can be attributed to the architecture rather than to training. In the first, the pretrained backbone is frozen, and only a new 8-class classification head is trained for 5 epochs. In the second, the upper part of the backbone is unfrozen while the lower layers remain frozen to preserve general low-level features. In addition, early stopping on validation loss ends training.

\begin{table}[!htb]
\caption{Model Comparison (Counted on the deployed TFLite graph)}
\label{tab:model-comp}
\centering
\footnotesize
\begin{tabular}{@{}L{3.1cm}L{2.2cm}L{2.2cm}@{}}
\toprule
 & \textbf{MobileNetV2} & \textbf{ResNet-18} \\
\midrule
\multicolumn{3}{@{}l}{\textit{Size}} \\
\quad Layers                       & 53         & 21 \\
\quad Weight + bias tensors        & 106        & 42 \\
\quad Parameters                   & 2.22\,M    & 11.18\,M \\
\addlinespace
\multicolumn{3}{@{}l}{\textit{Structure}} \\
\quad Block type                   & Inverted residual$^{\mathrm{a}}$ & Basic residual$^{\mathrm{b}}$ \\
\quad Activation                   & ReLU6 (capped) & ReLU (no cap) \\
\quad Depthwise convolutions       & 17         & -- \\
\quad After residual add           & nothing    & ReLU \\
\quad Standard 3x3 stride-1 convolutions & -- & 13\\
\addlinespace
\multicolumn{3}{@{}l}{\textit{Layers by what follows them}} \\
\quad ReLU6                        & 35         & -- \\
\quad ReLU                         & --         & 9 \\
\quad Residual add                 & 15         & 11 \\
\quad Nothing (linear)             & 3          & 1 \\
\bottomrule
\multicolumn{3}{@{}l}{\scriptsize $^{\mathrm{a}}$expand 1$\times$1, depthwise 3$\times$3, project 1$\times$1.\quad $^{\mathrm{b}}$two 3$\times$3 convolutions.}
\end{tabular}
\end{table}
\subsection{Hardware Platforms}
We run the same models on the four platforms in Table \ref{tab:platforms}, chosen so that each comparison changes one factor of the deployment stack.
For instance, the two CPUs execute the same TFLite files on different instruction sets, the GPU executes the same trained weights through a different runtime, and the Hailo-8 executes them through a different quantizer and memory organization (Section \ref{subsec:deployment}). The fault model remains as is, which will be discussed thoroughly in Section \ref{subsec:fault-model}.

Our server CPU is an Intel Core i9-13900KF with 24 cores (8 performance, 16 efficiency) and 32 threads. Its vector instructions determine which kernels inference software can use. It supports AVX2 (256-bit vectors, eight FP32 values per instruction), FMA (a multiply and an add with a single rounding), and AVX-VNNI (an 8-bit dot product accumulated into a 32-bit integer in one instruction), but not AVX-512 or AMX. The server GPU is an NVIDIA RTX 4080 (Ada Lovelace) with 76 streaming multiprocessors, 304 tensor cores, and 16 GB of GDDR6X memory without Error Correction Code (ECC), even on the host commodity desktops utilized, meaning a bit flip in a stored weight is neither corrected nor reported. On the GPU, models run under TensorRT, which selects a kernel for each layer at build time by timing candidates. Such a choice will affect how faults propagate, and this will be clarified further in Section \ref{sec:results}.

At the edge, the Raspberry Pi 5 (Broadcom BCM2712) provides four Arm Cortex-A76 cores (ARMv8.2-A, 2.4 GHz) and 8 GB of LPDDR4X memory. It runs the same TFLite files as the server CPU, so this comparison changes only the instruction set; its dot-product instructions serve 8-bit arithmetic as AVX-VNNI does on the server. 

The Hailo-8 NPU (26 TOPS \cite{2026-pi-AI-hat}, \cite{2021-Hailo-datasheet}, \cite{2026-Hailo-npus}) is attached through the AI HAT+ to the Raspberry Pi 5. It is a dataflow accelerator \cite{2026-Hailo-hailo-8a} that computes with low-precision integers; for both of our models, the compiler places the entire network in on-chip memory and reports no external-memory traffic during inference, so weights reside in the accelerator rather than in DRAM.

Such platforms have been characterized for space workloads mainly in terms of performance and power \cite{smcit2026}, 
but not for how they behave under hardware faults, such as bit flips in stored parameters, which is the focus of this study. 

\begin{table}[t]
\caption{Platforms Under Study}
\label{tab:platforms}
\centering
\scriptsize
\setlength{\tabcolsep}{3pt}
\begin{tabular}{@{}L{1.45cm}L{1.65cm}L{1.65cm}L{1.55cm}L{1.45cm}@{}}
\toprule
 & \textbf{Server CPU} & \textbf{Server GPU} & \textbf{RPi5 CPU} & \textbf{Hailo-8} \\
\midrule
Processor      & Intel i9-13900KF & NVIDIA RTX 4080 & Arm Cortex-A76 ($\times$4) & Hailo-8 NPU \\
Architecture   & x86-64 (AVX2, FMA, AVX-VNNI) & Ada, sm\_89 (tensor cores) & ARMv8.2-A (dot product) & Dataflow NPU \\
Weight memory  & 32\,GB DDR5 & 16\,GB GDDR6X & 8\,GB LPDDR4X & On-chip$^{\mathrm{a}}$ \\
ECC            & No & No & Not reported & Not reported \\
Runtime        & TFLite 2.15 + XNNPACK & TensorRT 10.0 & TFLite 2.15 + XNNPACK & HailoRT 4.20 \\
Model file     & .tflite & TensorRT engine (from ONNX) & .tflite (same files) & .hef \\
Formats tested & FP32, INT8 & FP32, TF32, FP16, INT8 & FP32, INT8 & INT8 \\
\bottomrule
\multicolumn{5}{@{}l}{\scriptsize $^{\mathrm{a}}$No external-memory traffic reported by the compiler for either model.}
\end{tabular}
\end{table}
\subsection{Deployment}\label{subsec:deployment}

After training, each model is converted with the TFLite converter into two files: an FP32 model and an INT8 model obtained by full-integer post-training quantization. In the FP32 file, weights and biases are stored as 32-bit floats. In the INT8 file, weights are stored as 8-bit integers, while biases are stored as 32-bit integers. The fault injection model discussed in Section~\ref{subsec:fault-model} targets these stored tensors. Both CPUs run the same files through XNNPACK, TFLite’s default CPU backend, which selects a kernel for each layer according to the instruction set, clarifying what was mentioned earlier. 

However, to run things on the GPU, we convert the same TFLite files to ONNX (tf2onnx 1.16.1) and compile them with TensorRT 10.0.1 into engines, executables optimized for the specific GPU. The GPU and the CPUs therefore hold the same trained weights, which we verify by matching every ONNX tensor to its TFLite counterpart by value. Per model, we build:
\begin{itemize}
    \item An FP32 engine that computes in full FP32 (TF32 disabled).
    \item A TF32 engine that stores FP32 weights but lets tensor cores multiply with a 10-bit mantissa.
    \item An FP16 engine where TensorRT converts weights to FP16 at build time, so faults are applied to 16-bit values.
    \item The INT8 engine, which is built from the quantized TFLite model expressed as an ONNX graph with quantize/dequantize nodes.
\end{itemize}

To write the corrupted weights into a built engine without rebuilding it, we use TensorRT's refit feature, which replaces the stored weights of an engine while keeping its compiled kernels. 
This requires building the engines with refit enabled; we measured no speed difference between these and default engines. All engines use batch size 1, matching onboard inference of one image at a time.

Nonetheless, TensorRT supports only symmetric quantization, so we convert the zero points to 0 and adjust the scales accordingly, and it keeps biases in float32 rather than 32-bit integers. The GPU INT8 model therefore stores its biases differently from the CPU INT8 model, a difference that will be examined in Section~\ref{sec:results}.

The Raspberry Pi~5 runs the same FP32 and INT8 TFLite files as the server CPU, with the same TFLite version (2.15.1) and the XNNPACK backend, so the two CPUs execute bit-identical models. 

For the Hailo-8, the trained FP32 model is compiled with the Hailo Dataflow Compiler (DFC-3.33), which uses its own quantizer rather than TFLite’s. We use optimization level 2 for both models, which collects calibration statistics from 64 training images and then fine-tunes the quantized weights on 1,024 training images (quantization-aware fine-tuning); the INT8 weights therefore differ from the TFLite INT8 weights. Weights are stored as 8-bit integers, while the compiler generates biases and requantization parameters; for ResNet-18, the input normalization is folded into the model as an additional stored layer. The result is a single compiled program (HEF) that HailoRT loads onto the accelerator.

Table~\ref{tab:deployed} lists the stored size and clean accuracy of each deployed model. The two models balance the classes differently: MobileNetV2 reaches 82.7\% plain and 78.7\% per-class accuracy, whereas ResNet-18 favors the rare classes more strongly, with 86.7\% per-class but only 64.0\% plain accuracy.

\begin{table}[!htb]
\caption{Deployed Models}
\label{tab:deployed}
\centering
\footnotesize
\setlength{\tabcolsep}{4pt}
\begin{tabular}{@{}lcccc@{}}
\toprule
 & \multicolumn{2}{c}{\textbf{MobileNetV2}} & \multicolumn{2}{c}{\textbf{ResNet-18}} \\
\cmidrule(lr){2-3}\cmidrule(l){4-5}
 & FP32 & INT8 & FP32 & INT8 \\
\midrule
File size (MB)              & 8.91 & 2.72 & 44.72 & 11.33 \\
Weight storage              & FP32 & INT8$^{\mathrm{a}}$ & FP32 & INT8$^{\mathrm{a}}$ \\
Bias storage                & FP32 & INT32$^{\mathrm{b}}$ & FP32 & INT32$^{\mathrm{b}}$ \\
\addlinespace
\multicolumn{5}{@{}l}{\textit{Tensors (number of values)}}\\
\quad Layers (tensors)          & \multicolumn{2}{c}{53 (106)} & \multicolumn{2}{c}{21 (42)} \\
\quad Weight (min/mean/max)     & \multicolumn{2}{c}{288 / 41.5k / 410k} & \multicolumn{2}{c}{4.1k / 532k / 2.36M} \\
\quad Bias (min/mean/max)       & \multicolumn{2}{c}{8 / 322 / 1,280} & \multicolumn{2}{c}{8 / 229 / 512} \\
\quad Total weights / biases    & \multicolumn{2}{c}{2.2M / 17.1k} & \multicolumn{2}{c}{11.2M / 4.8k} \\
\addlinespace
\multicolumn{5}{@{}l}{\textit{Clean accuracy / macro accuracy (\%)}}\\
\quad Server CPU & 82.7 / 78.7 & 80.5 / 80.5 & 64.0 / 86.7 & 68.0 / 87.2 \\
\quad Server GPU & 82.7 / 78.7 & 82.1 / 77.6 & 64.0 / 86.7 & 69.3 / 87.1 \\
\quad RPi5 CPU   & \multicolumn{4}{c}{identical to Server CPU$^{\mathrm{d}}$} \\
\quad Hailo-8$^{\mathrm{c}}$ & -- & 78.5 / 77.7$^{\mathrm{e}}$ & -- & 88.0 / 91.0$^{\mathrm{e}}$ \\
\bottomrule
\multicolumn{5}{@{}l}{\scriptsize $^{\mathrm{a}}$Per-channel scales; full-integer quantization (8-bit activations).}\\
\multicolumn{5}{@{}l}{\scriptsize $^{\mathrm{b}}$On the GPU, stored as FP32 with symmetric scales.}\\
\multicolumn{5}{@{}l}{\scriptsize $^{\mathrm{c}}$Integer only; quantized by the Hailo Dataflow Compiler, not TFLite.}\\
\multicolumn{5}{@{}l}{\scriptsize $^{\mathrm{d}}$Same predictions as the server CPU on all 200 fault-set images.}\\
\multicolumn{5}{@{}l}{\scriptsize $^{\mathrm{e}}$Measured on the 200-image fault set, not the full test set.}
\end{tabular}
\end{table}
\section{Methodology}\label{sec:methodology}

This section covers the evaluation done on each deployed model. First, we define the fault model in \ref{subsec:fault-model} and, second, how we measure the fault outcome in \ref{subsec:metrics}. Third, we describe the two ways fault locations are sampled in \ref{subsec:identical-replay}. In \ref{subsec:injecting-fault-on-every-platform}, we cover how faults are injected into each platform's stored format. After the validation checks in \ref{subsec:validation}, we list the five experimental campaigns behind the results in Section V \ref{subsec:experimental-campaigns}.

\subsection{Fault Model}\label{subsec:fault-model}
A \textbf{Single-Event Upset (SEU)} is a radiation-induced error in which a state flips, but the hardware is not permanently damaged. Outer space is not the only environment where SEUs are handled; they also occur on the ground, at lower rates, for example at high altitude and in data centers. Hence, we model SEUs as bit flips in the stored parameters of the deployed model: the weights and biases that remain in memory for the entire mission. We use three terms throughout. A \textbf{layer} is one convolution or fully connected operation; in the deployed models, batch normalization is folded into the preceding convolution, so every layer stores exactly one \textbf{weight tensor} and one \textbf{bias tensor}, the arrays holding its weights and its biases. The \textbf{elements} of a tensor are the individual numbers. MobileNetV2 has 53 layers (106 tensors) and ResNet-18 has 21 (42 tensors). Weight tensors are far larger than bias tensors: biases hold only 3.0\% (MobileNetV2) and 0.17\% (ResNet-18) of the stored INT8 bits. A \textbf{fault} is an XOR operation of one or more randomly chosen bits in a stored value. The fault is applied before inference and persists throughout the whole evaluation in the same way a corrupted weight remains in unprotected memory. We flip 1, 2, 4  or 8 bits per fault, at independent random positions. Faults are applied to the representation each platform actually stores: 32-bit floats for FP32, 16-bit floats for the FP16 GPU engine, and 8-bit integers (with 32-bit biases where present) for INT8. 

\subsection{Metrics}\label{subsec:metrics}
Each faulty model is evaluated on a fixed set of 200 test images, stratified by class: up to 25 images per class, all available images for the rarer classes, and the remainder from “other” (other 62; crater, dark dune, slope streak and bright dune 25 each; swiss cheese 24; spider 10; impact ejecta 4). The same images are used on every platform. For each fault, we compare the results from the faulty model with those from the fault-free model on the same platform and record the following metrics:
\begin{itemize}
    \item \textbf{Severe-fault rate:} We developed this metric to facilitate comparison later. It is the fraction of faults that reduce per-class (macro) accuracy by more than 5 percentage points. We use macro accuracy because the evaluation set is imbalanced, and we average the eight per-class accuracies. One misclassified image in the smallest class, which is impact ejecta and has only four images, changes macro-accuracy by $25/8 = 3.125$ points. Hence, 5 points is chosen so that no fault affecting a single image counts as severe. 
    Let $\mathcal{F}$ be the set of injected faults, $C\!=\!8$ the number of classes,
and $n_c$ the number of evaluation images of class $c$. The\textit{ macro accuracy} $A$ of a
model is:
\begin{equation}
A = \frac{1}{C}\sum_{c=1}^{C} \frac{\text{correct}_c}{n_c},
\end{equation}
and the accuracy drop due to fault $f$ is $\Delta_f = A_{\text{clean}} - A_f$, in
percentage points. The severe-fault rate is thus
\begin{equation}
S = \frac{1}{|\mathcal{F}|} \sum_{f \in \mathcal{F}}\mathbf{1}\left[\Delta_f > 5\right],
\end{equation}
where $\mathbf{1}[\cdot]$ is $1$ if fault $f$ lowers macro accuracy by
more than 5 percentage points and $0$ otherwise. Because $\mathcal{F}$ is drawn by one of the two sampling modes (Section~\ref{subsec:sampling}), $S$ estimates the severe-fault rate of that mode.

We say a configuration is \textbf{more vulnerable}, or \textbf{less robust}, than another when its severe-fault rate is higher under the same sampling mode and fault count.

\item A fault is \textbf{effective} if it changes at least one prediction relative to the
clean model. For the set of effective faults $\mathcal{E} \subseteq \mathcal{F}$,
the share of them that are severe is
\begin{equation}
S_{\mathcal{E}} = \frac{\left|\{f \in \mathcal{E} : \Delta_f > 5\}\right|}{|\mathcal{E}|}.
\end{equation}

\item A fault is \textbf{masked} if no predictions are changed.
    
\item \textbf{Golden SDC rate:} The fraction of predictions whose top-1 class differs from that of the fault-free model, regardless of whether they are correct. This metric corresponds to the SDC-1 metric of Li et al. \cite{litrev:DNN-accelerators-NVIDIA}, which captures faults that change individual predictions without changing accuracy.

\item \textbf{Detected rate:} The fraction of faults that produce a non-finite (NaN or Inf) output, which a simple runtime check would catch. All other errors are silent.

\item \textbf{Confidence intervals:} All rates are reported with 95\% Wilson score intervals.
\end{itemize}

\subsection{Sampling Modes}\label{subsec:sampling}
Fault locations are sampled in two ways, to find which layers are fragile and how likely a random bit flip is to be severe.
In the CPU and GPU models, every layer stores one weight tensor and one bias tensor, so the model stores $L$ tensors in total. For a tensor $t$ with $|t|$ bits, let $s(t)$ be the fraction of its bits whose 1-bit flip is severe. A sampling mode draws a tensor $T$ at random and then a uniformly random bit of $T$, so its severe-fault rate for 1-bit faults is $\mathbb{E}[s(T)]$; the two modes differ only in how $T$ is drawn. We define $s(t)$ for the CPU and GPU models, in which every layer stores one weight and one bias tensor. 

Using these definitions we define two sampling modes:

\subsubsection{Tensor Mode}
This experiment measures which layers are fragile: every stored tensor
receives the same number of faults, regardless of its size.
Hence, assuming $t$ is some tensor, $\Pr(T=t)=1/L$ and
\begin{equation}
S_{\mathrm{ten}} = \frac{1}{L}\sum_{t} s(t).
\end{equation}

For each tensor and bit count, we flip bits at random positions 50 times. 50 faults per tensor are enough: after the first 30 trials, the network-level rate $S_{\text{ten}}$ changes by at most 0.4 percentage points, and its 95\% interval (at most $\pm$2.1 points) is far smaller than the differences we report.

\subsubsection{Memory Mode}
The targeted bit is drawn uniformly over all bits of all stored tensors, so a tensor is hit in proportion to its size,
$\Pr(T=t)=|t|/\sum_{t'}|t'|$, and
\begin{equation}
S_{\mathrm{mem}} = \frac{\sum_{t} |t|\, s(t)}{\sum_{t} |t|}.
\label{eq:smem}\end{equation} 

Because 1- and 2-bit faults are rarely severe, especially in INT8, we inject 10,000 of them to narrow the confidence intervals, and 2,000 at 4 and 8 bits. Table~\ref{tab:campaigns} lists the faults injected on each platform.

As a consistency check of Equation \ref{eq:smem}, we predict $S_{\text{mem}}$ by weighting each tensor’s tensor-mode rate by its share of stored bits. The prediction falls within the 95\% interval of the measured memory-mode rate in all 12 configurations (both models; CPU FP32 and INT8; GPU FP32, TF32 and FP16), e.g., 0.62\% predicted vs. 0.60\% measured for MobileNetV2 INT8. 

\begin{table}[t]
\caption{Fault campaigns per platform (faults per model and format)}
\label{tab:campaigns}
\centering
\resizebox{\columnwidth}{!}{%
\begin{tabular}{@{}llll@{}}
\toprule
Platform & Formats & Tensor mode & Memory mode \\
\midrule
x86 CPU & FP32, INT8 & 50/tensor, 1--8 bits$^{\mathrm{a}}$ & 24{,}000$^{\mathrm{b}}$ \\
GPU & FP32, TF32, FP16, INT8 & 50/tensor, 1--8 bits$^{\mathrm{a}}$ & 24{,}000$^{\mathrm{b}}$ \\
GPU, no Winograd & FP32 & -- & GPU replay, 10000, 1 bit\\
Arm CPU & FP32, INT8 & x86 replay, 1 bit$^{\mathrm{c}}$ & x86 replay, 1 bit$^{\mathrm{c}}$ \\
Hailo-8 & INT8 & 50/tensor, 1 bit$^{\mathrm{d}}$ & 1{,}000, 1 bit$^{\mathrm{d}}$ \\
\bottomrule
\multicolumn{4}{@{}l}{$^{\mathrm{a}}$1, 2, 4, 8 bits. MobileNetV2: 106 tensors (21{,}200 faults); ResNet-18: 42 tensors (8{,}400).} \\
\multicolumn{4}{@{}l}{$^{\mathrm{b}}$10{,}000 each at 1 and 2 bits; 2{,}000 each at 4 and 8 bits.} \\
\multicolumn{4}{@{}l}{$^{\mathrm{c}}$Same faults as x86, re-run on a subset (Section IV-D)} \\
\multicolumn{4}{@{}l}{$^{\mathrm{d}}$Weights only.} \\
\end{tabular}}
\end{table}

\subsection{Identical-Fault Replay}\label{subsec:identical-replay}
To compare two platforms, or two engines on the same GPU, we give them the same faults by replaying logged faults using the same random seed. This means both paths receive identical bit-corruptions of the same stored tensors and are evaluated on the same images. Comparing outcomes fault by fault isolates the effect of the platform from sampling noise. In other words, both platforms will classify the same 200 images; thus, a difference in the outcome comes from the platform, not from different faults.

Because replaying every fault would take too long on the embedded CPU, and knowing that most faults will not cause significant changes, we replay a subset of the 1-bit memory-mode faults:
\begin{itemize}
    \item \textbf{Effective faults}: every fault that changed at least one prediction, up to 1,000. If there are more than 1,000, we keep all severe faults and randomly pick the rest.
    \item \textbf{Masked faults}: 300 random faults that cause no change.   
\end{itemize}
For tensor mode, we replay all severe 1-bit weight faults (up to 100) and 200 randomly chosen others per format.

Each replayed fault is weighted by the number of faults in the full campaign it represents, so the reported rates estimate those of the full campaign. We use this replay whenever two platforms run the same stored model: the x86 and Arm CPUs, the GPU with and without Winograd kernels, and the GPU against the CPU. It does not apply to the Hailo-8, whose quantizer stores different values, so there we run a separate campaign of the same design (elaborated below).

\subsection{Injecting Faults on Each Platform}\label{subsec:injecting-fault-on-every-platform}
On every platform the fault is applied to the stored weights and biases in the format that platform uses, followed by comparing the faulty model to the clean model on the same platform. To note, on the Hailo-8 only weights are reachable. 

On CPUs (x86 and ARM), the TFLite model file is loaded into memory, containing the weights and biases. After selecting the bytes of the target tensor, we flip the chosen bits and start the TFLite interpreter from the modified copy. Nothing is written to disk. Both CPUs run the same files, so the same fault corrupts the same bytes on both.

On the other hand, for the GPU, we use TensorRT, which compiles the model into an engine and chooses its kernels when the engine is built. Per each precision (FP32, TF32, FP16, INT8), we build one engine once with refitting enabled. For each fault, we use TensorRT’s refit feature to replace the corrupted tensor in the engine, classify the 200 images, and then refit the original values back. This keeps the kernels the same for every fault. The bit flip is applied in the format stored in the engine. Moreover, to study the kernel algorithm, we build a second FP32 engine in which TensorRT is not allowed to choose Winograd convolution kernels, and we inject the same faults into it.

For the Hailo-8 NPU, we use the \textit{.hef} file and load it on it through the Raspberry Pi 5. We flip the bit in the compiler’s quantized 8-bit weights, compile a new program for each fault, and run it on the real chip. We use the chip rather than the Hailo emulator, because the emulator ignores edits to the integer weights. We inject only into weights: in ten probes, edits to biases, the output stage, and the average-pooling layer did not change the chip’s output. In addition, compiling one program takes about 25 s for MobileNetV2 and 60 s for ResNet-18, which limits the number of Hailo faults. 

\subsection{Validation}\label{subsec:validation}
To confirm that the faults are injected as intended and that the outcome can be reproduced, we use five checks:
\begin{itemize}
\item \textbf{Clean models:} each faulty model is compared with the fault-free model's predictions on the same 200 images and platform.
\item \textbf{Correct location:} every replayed fault produces the same fingerprint (a hash of the changed bytes and values) on the x86 and ARM CPUs. On the GPU, each TFLite tensor is matched to its TensorRT weight by name and size, and the original values are refit and checked after each fault.
\item \textbf{Same fault, same effect:} replaying the GPU's exponent-MSB faults on the CPU gives the same accuracy drop, except in layers where TensorRT uses Winograd kernels.
\item \textbf{Reproducibility:} re-running logged faults gives identical outcomes on the GPU and ARM, and on the x86 with different thread counts.
\item \textbf{Hailo-8:} two separate compilations of the clean model give identical outputs on the chip, so differences come from the fault, not the compiler. Before the campaign, we probed which parameters reach the chip.
\end{itemize}

\subsection{Experimental Campaigns}\label{subsec:experimental-campaigns}
We ran five campaigns, and we report the results in each subsection of Section \ref{sec:results} respectively and in Table \ref{tab:campaigns}.

\subsubsection{CPU Baseline (\ref{subsec:results-CPU-baseline})}
To understand fault sensitivity in a baseline form, we run on the x86 CPU, both models in FP32 and INT8. Each model is run in tensor mode (50 faults per tensor at 1, 2, 4 and 8 flipped bits) and memory mode (10,000 faults at 1 and 2 bits and 2,000 at 4 and 8 bits). In addition, we compute, for every INT32 bias channel, the bit position $k^*$ at and above which a single flip saturates the channel (Eq.~\ref{eq:kstar}), directly from the model file, with no additional injections.

\subsubsection{x86 vs. ARM (\ref{subsec:res-x86vsARM})}
We replay a subset of the 1-bit faults from campaign 1 on the Raspberry Pi 5 with 6,218 faults in total (Section \ref{subsec:identical-replay}).

\subsubsection{GPU and Kernel Algorithm (\ref{subsec:res-gpu-wino})} 
We repeated the first campaign on TensorRT engines in FP32, TF32, and FP16. We then replayed the same 10,000 1-bit memory-mode faults on a second FP32 engine built without Winograd kernels.

\subsubsection{INT8 toolchains (\ref{subsec:res-quantizers})}
The same design of the first campaign was executed on the TensorRT INT8 engine, in addition to a separate weights-only campaign on the Hailo-8. This campaign included 50 faults per tensor in tensor mode and 1,000 faults in memory mode (all 1 bit).

\subsubsection{Threshold Sensitivity (\ref{subsec:res-threshold})}
No new faults: we recompute the severe-fault rates of campaigns 1, 3 and 4 at thresholds of 1 to 20 percentage points of macro accuracy.

\section{Results}\label{sec:results}

Following the campaigns of Section~\ref{subsec:experimental-campaigns}, we ask whether INT8 is more robust than FP32 (\ref{subsec:results-CPU-baseline}) and whether the instruction set (\ref{subsec:res-x86vsARM}), kernel algorithm (\ref{subsec:res-gpu-wino}), INT8 toolchain (\ref{subsec:res-quantizers}), or severity threshold (\ref{subsec:res-threshold}) changes the outcome. All rates are for 1-bit faults unless stated otherwise.

\begin{figure}[t]
\centering
\includegraphics[width=0.8\linewidth]{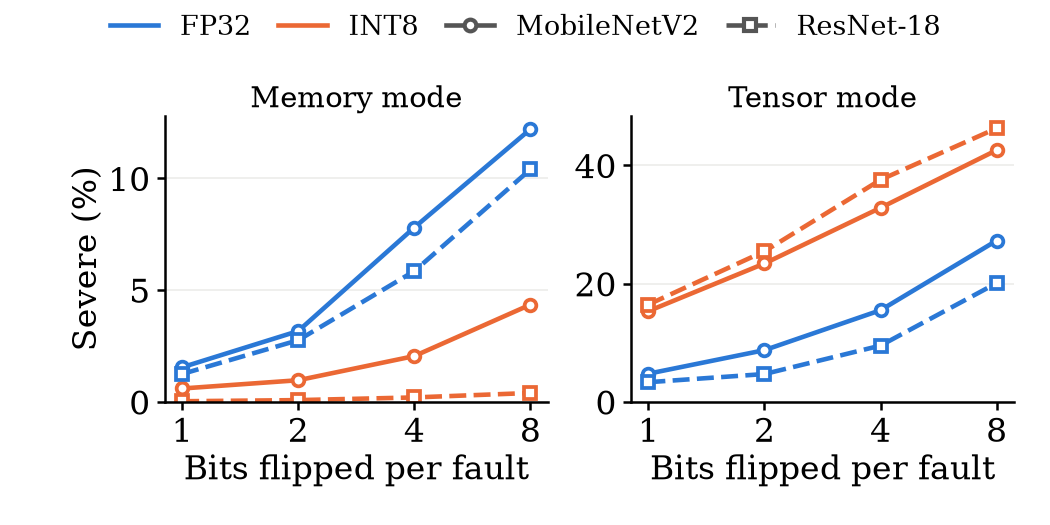}
\caption{Severe-fault rate vs.\ number of flipped bits on the x86 CPU. Color: number format; line style: model.}
\label{fig:bitcount}
\end{figure}

\subsection{CPU Baseline: Number Format}\label{subsec:results-CPU-baseline}
Our first set of results answers the question of the number format's impact on fault sensitivity, i.e., whether INT8 is more or less robust than FP32 on the same CPU.

\begin{figure}[t]
\centering
\includegraphics[width=0.85\linewidth]{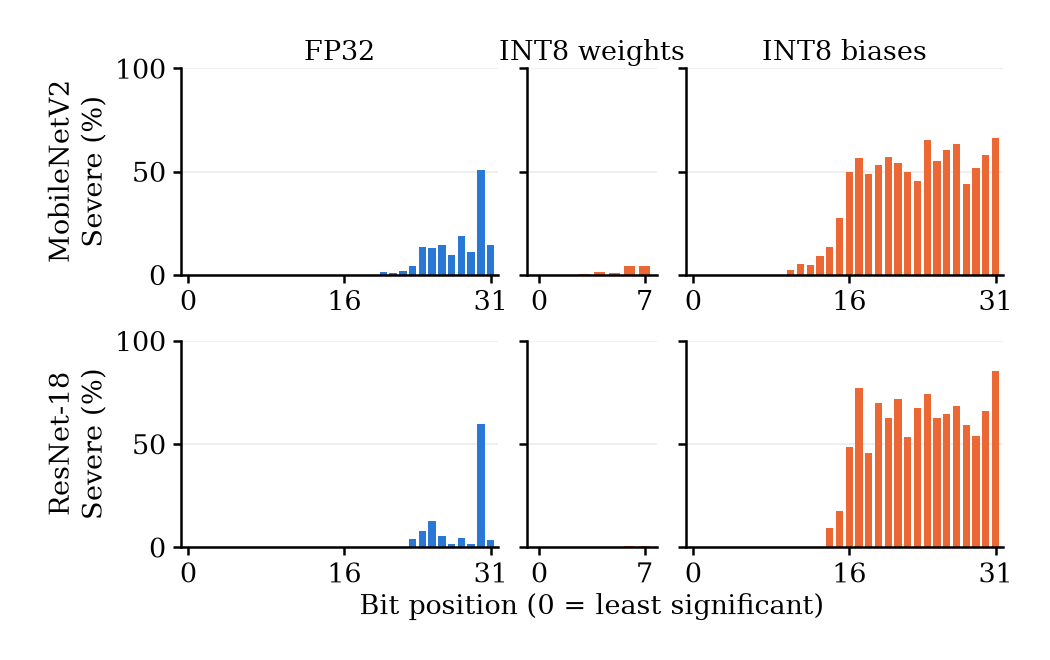}
\caption{Severe-fault rate of 1-bit faults by flipped bit position (tensor mode, x86 CPU). Each bar is one bit position.}
\label{fig:bitpos}
\end{figure}

\begin{figure}[t]
\centering
\includegraphics[width=0.75\linewidth]{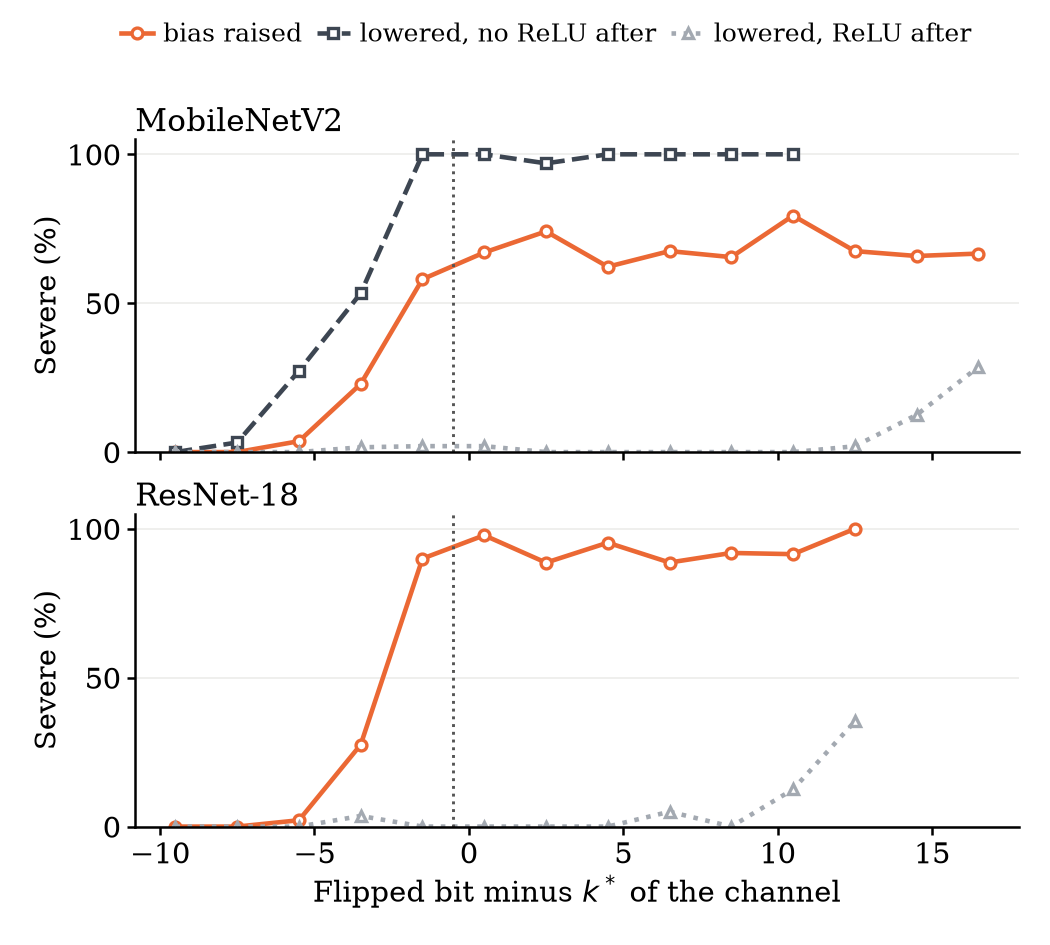}
\caption{Severe-fault rate of 1-bit INT32 bias faults by flipped bit relative to the
channel's $k^\ast$ (dotted line; tensor mode, x86 CPU). ResNet-18 has no
layer without a ReLU after it.}
\label{fig:kstar}
\end{figure}

Fig.~\ref{fig:bitcount} gives an overview: for both models and both formats, the severe-fault rate grows with the number of flipped bits, in both sampling modes. To explain these rates, we first analyze, without experiments, what a single flip can do; Figs.~\ref{fig:bitpos} and~\ref{fig:kstar} then test this analysis against the measured faults.

We first relate the change a flip makes to one stored element (a single weight or bias) to its effect on the layer's output. A flip changes the layer's pre-activation by $\Delta y$; we call it
\emph{critical} if $|\Delta y|$ exceeds the layer's output range
$R_{\mathrm{out}}$, the range of values the layer's output normally takes.
\begin{itemize}
\item \emph{FP32:} For a stored value $v$, flipping exponent bit $23+j$ scales a value by
$2^{\pm2^j}$, whereas mantissa and sign flips change it by at most $2|v|$.
For most trained values, $2^{-15}\le|v|<2$, the exponent has the form
$0111\,xxxx$: flipping bit 30 multiplies the value by $2^{128}$ (critical),
flipping bits 27--29 shrinks it to almost $0$, which removes the weight and is severe only when that weight matters; and flipping bits 23--26 scales it by at most $2^{\pm8}$ (partly critical). 

\item \emph{INT8 weights:} a weight is stored as an integer $q\in[-128,127]$ times a per-channel scale; a flip keeps $q$ in this range, so the corrupted
weight is at most the largest weight of its channel and adds one bounded term, so a single weight bit flip is rarely critical. In particular, no INT8 weight bit is severe in more than 4\% of faults as in Fig. \ref{fig:bitpos}, and the worst cases are in layers with small fan-in, such as depthwise convolutions. 
\item \emph{INT32 biases:} a bias is added directly to the layer's sum. In the INT8 model, the layer's input, weights and output are INT8 values with scales $\sigma_{\mathrm{in}}$, $\sigma_w$ and $\sigma_{\mathrm{out}}$ (the real value of one integer step) ; the sum of input--weight products is kept in 32 bits with scale $\sigma_{\mathrm{in}}\sigma_w$, and the INT32 bias uses this same scale. Flipping bit $k$ therefore shifts the pre-activation by $2^k\sigma_{\mathrm{in}}\sigma_w$ for every input.
The layer rescales its INT32 sum to an INT8 output with 256 levels of size $\sigma_{\mathrm{out}}$, so its full width, the distance between the lowest and highest representable values, is $255\,\sigma_{\mathrm{out}}$ and $R_{\mathrm{out}}\le255\,\sigma_{\mathrm{out}}$.
Hence a flip of any bit
\begin{equation}
k \ge k^* = \log_2\!\left(\frac{255\,\sigma_{\mathrm{out}}}{\sigma_{\mathrm{in}}\,\sigma_w}\right)
\label{eq:kstar}
\end{equation}
saturates the channel for every input. A flip of a slightly lower bit gives a smaller shift, which may still saturate the channel when its output is already close to a limit. A sufficiently large positive shift drives the channel to its upper limit, and a negative one to its lower limit; if a ReLU follows the layer, the negative shift sets the channel to zero.
\end{itemize}

Fig.~\ref{fig:bitpos} matches this analysis: FP32 faults are severe mainly at bit 30, with smaller bars at bits 23--29, and INT8 weight bits are rarely severe.
For INT32 biases, Fig.~\ref{fig:kstar} aligns each fault with the $k^\ast$ of its channel, computed from the stored scales. Faults below $k^\ast$ are severe in 9.2\% (MobileNetV2) and 8.3\% (ResNet-18) of cases, and faults at or above it in 51.9\% and 66.7\%.
The severe-fault rate rises over the few bits below $k^\ast$ and then plateaus. Above $k^\ast$, raising the bias is severe in 68\% and 93\% of cases. Lowering it is severe in 99.5\% of cases when no ReLU follows the layer (MobileNetV2's linear bottlenecks), but in at most 3\% when a ReLU follows, because the ReLU sets the channel to zero.

Whether INT8 is more robust than FP32 depends on how faults are counted (Table \ref{tab:cpu}). For instance, the severe-fault rate of 1-bit faults on the x86 CPU shows that for memory mode, INT8 is more robust than FP32: 0.60\% vs. 1.55\% for MobileNetV2 and 0.03\% vs. 1.25\% for ResNet-18.
These rates are reported per upset, and a single upset is a rare event. 
What matters is how they accumulate. Since a corrupted parameter stays in memory, one severe fault degrades every inference until the model is reloaded, and over a long mission the upsets accumulate, so even a 1.55\% chance per upset becomes likely over time.
Per tensor (tensor mode), INT8 is less robust: 15.4\% vs. 4.77\% and 16.5\% vs. 3.33\%. The same ordering holds when 2, 4, or 8 bits are flipped per fault (Fig. \ref{fig:bitcount}).

This reversal follows from the two sampling modes
(Section~\ref{subsec:sampling}). Splitting the tensors into weights and
biases, one of each per layer,
\begin{equation}\label{eq:split}
S_{\mathrm{ten}}=\tfrac12\big(\bar s_W+\bar s_b\big),\qquad
S_{\mathrm{mem}}=(1-\beta)\,s_W+\beta\,s_b,
\end{equation}
where $\bar s_W,\bar s_b$ are the average weight and bias rates, $s_W,s_b$ the
same rates weighted by tensor size, and $\beta$ the bias share of stored
bits. Equivalently, with $T$ uniform over tensors,
\begin{equation}
S_{\mathrm{mem}}=S_{\mathrm{ten}}+\frac{\operatorname{Cov}\big(|T|,s(T)\big)}{\mathbb{E}|T|},
\label{eq:cov}
\end{equation}
so the modes disagree when tensor size and fragility are correlated. In INT8, weight flips are rarely severe, while bias flips from about bit $k^*$ upward often are, and biases are small ($\beta=3.009\%$ in MobileNetV2 and
$0.172\%$ in ResNet-18): the covariance is strongly negative, so memory mode reflects the robust weights and tensor mode the fragile biases. In FP32, weights and biases share the same numerical representation, resulting in a much weaker covariance between tensor size and severe-fault rate. 

Table~\ref{tab:cpu_roles} confirms this. TFLite stores INT8 weights as 8-bit integers but biases as 32-bit integers, so one flipped high bias bit shifts the output of a whole channel. Fig. \ref{fig:bitpos} shows this per bit: bias bits from about bit 15 upward are severe in roughly half of the cases or more, whereas no INT8 weight bit exceeds 4\%.
Biases are only 3.0\% (MobileNetV2) and 0.17\% (ResNet-18) of the stored INT8 bits, so memory mode rarely hits them. Nevertheless, they
cause 50 of the 60 severe INT8 faults in MobileNetV2 and all 3 in ResNet-18. 
In MobileNetV2, bias faults are severe in 15.6\% of memory-mode cases versus 0.10\% for weight faults.
On the other hand, in tensor mode, where every bias tensor gets as many faults as every weight tensor, biases receive about half of the faults and dominate the rate. The severe-fault rate in this mode jumps to 29.3\% for biases vs. 1.43\% for weights. The bias rate itself differs between the modes because bias tensors differ in fragility and the two modes weight them differently. 

The two formats also fail differently. When an FP32 fault changes at least one prediction, it is often severe ($S_{\mathcal{E}}=15.8\%$ and $39.8\%$); when an INT8 fault does, it rarely is ($2.2\%$ and $0.09\%$). This matches the analysis: FP32 severe faults come mainly from bit 30, the highest exponent bit (51\% and 59\% severe; Fig. \ref{fig:bitpos}), which multiplies a weight by a very large factor. Most effective INT8 faults hit weights, where a flip changes the value by a bounded amount.

\emph{Takeaway: INT8 is robust per stored bit, but its 32-bit biases are its weak point, and a per-tensor evaluation exposes this.}

\begin{table}[t]
\caption{Severe-fault rate (\%) of 1-bit faults on the x86 CPU}
\label{tab:cpu}
\centering
\footnotesize
\begin{tabular}{@{}lcccc@{}}
\toprule
 & \multicolumn{2}{c}{MobileNetV2} & \multicolumn{2}{c}{ResNet-18} \\
\cmidrule(lr){2-3}\cmidrule(l){4-5}
 & FP32 & INT8 & FP32 & INT8 \\
\midrule
Memory mode, $S$ & 1.55 & 0.60 & 1.25 & 0.03 \\
Tensor mode, $S$ & 4.77 & 15.4 & 3.33 & 16.5 \\
Memory mode, $S_{\mathcal{E}}$ & 15.8 & 2.2 & 39.8 & 0.09 \\
\bottomrule
\end{tabular}
\end{table}

\begin{table}[t]
\caption{Severe-fault rate (\%) of 1-bit INT8 faults by target, x86 CPU}
\label{tab:cpu_roles}
\centering
\footnotesize
\begin{tabular}{@{}lcccc@{}}
\toprule
 & \multicolumn{2}{c}{MobileNetV2} & \multicolumn{2}{c}{ResNet-18} \\
\cmidrule(lr){2-3}\cmidrule(l){4-5}
 & Weights & Biases & Weights & Biases \\
\midrule
Memory mode & 0.10 & 15.6 & 0.00 & 18.8$^{\mathrm{a}}$ \\
Tensor mode & 1.43 & 29.3 & 0.19 & 32.8 \\
\bottomrule
\multicolumn{5}{@{}l}{$^{\mathrm{a}}$Only 16 bias faults (biases are 0.17\% of the bits).} \\
\end{tabular}
\end{table}

\subsection{x86 vs. ARM}\label{subsec:res-x86vsARM}
To clarify whether the processor's instruction set changes fault outcomes, we ran the same TFLite files on the x86 server and the ARM Raspberry Pi~5. Their vector instruction sets differ: the x86 uses AVX2 and AVX-VNNI, which process 256 bits (eight FP32 values) per instruction, while the Arm uses NEON and SDOT, which process 128 bits (four FP32 values). Each also has its own instruction for 8-bit dot products. As a result, the two CPUs group and order the additions in a layer's sums differently.
Yet, there were no changes, even when we replayed the faults for MobileNetV2 and ResNet18 in both FP32 and INT8 formats. 
Every fault produced the same predictions on both CPUs for all 200 images, where each faulty prediction and clean model prediction agree. As a result, the weighted severe-fault rates are identical: 1.55\% (FP32) and 0.60\%
(INT8) for MobileNetV2, and 1.25\% and 0.03\% for ResNet-18. The bias faults
replayed from tensor mode also give the same results on both CPUs.

To note, both CPUs use the same kernel library (XNNPACK), which computes each layer with the same algorithm. So the only different factor here is the instruction set, and changing it does not change how a corrupted weight propagates. We also replayed 925 1-bit weight faults from tensor mode, including every severe one (up to 100 per format); all again give identical predictions on both CPUs. In total, 6{,}218 faults and 1{,}243{,}600 faulty predictions agree.

\emph{Takeaway: changing the processor's instruction set, with the same runtime
and kernels, does not change fault outcomes.}

\subsection{GPU and Winograd: Kernel Algorithm}\label{subsec:res-gpu-wino}
In this experiment, we study whether the kernel algorithm selected by the runtime changes fault outcomes using TensorRT. The GPU runs the same trained weights as the CPU, but through TensorRT, which chooses its own convolution kernels when it builds the engine.
For 3×3 convolutions with stride 1, TensorRT often uses Winograd kernels \cite{Lavin15b}. Instead of sliding the filter over the input, Winograd converts each 3×3 filter and each 4×4 input tile into a transformed form, multiplies them element by element, and converts the result back. The output is the same, but a corrupted weight now enters through the transformed filter, so its effect can differ from that of direct convolution on the CPU.
We observe this only on the ResNet-18 model because MobileNetV2 has almost no layers that Winograd can speed up. MobileNetV2's convolutions are 1$\times$1, depthwise 3$\times$3, or a stride-2 first layer, none of which TensorRT executes with Winograd. Another key is that, for MobileNetV2, the GPU and the CPU behave alike: 1.75\% vs.\ 1.55\% of 1-bit memory faults are severe in FP32 (Table~\ref{tab:gpu}). On the other hand, for ResNet-18, the GPU has twice the severe-fault rate of the CPU: 2.68\% vs.\ 1.25\%. 

As also shown in Table \ref{tab:gpu}, disabling Winograd kernels and replaying the same 10{,}000 faults lowers the rate to 1.30\%, which is close to the CPU. Knowing that we will not witness change in MobileNetV2, we still rebuilt its engine in the same way with Winograd disabled, and the rate was unchanged. 

\begin{figure}[t]
\centering
\includegraphics[width=0.9\linewidth]{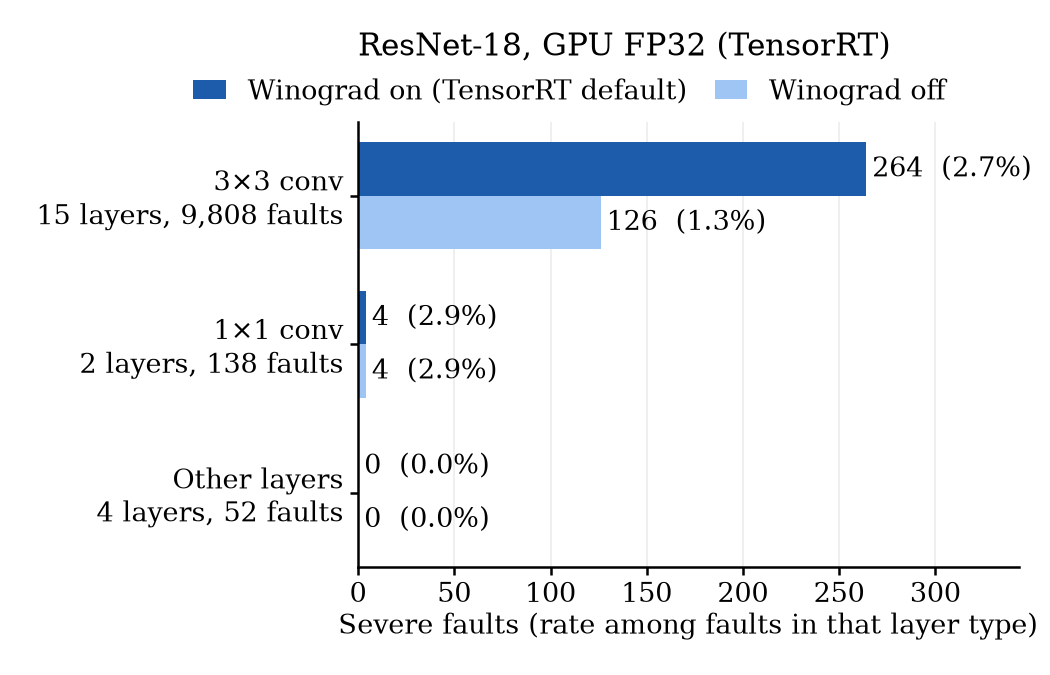}
\caption{Severe faults by layer type for the same 10{,}000 1-bit faults with Winograd kernels on (TensorRT default) and off. Percentages: rate among faults that hit that layer type.}
\label{fig:winograd}
\end{figure}

Fig. \ref{fig:winograd} shows that all 138 additional severe faults occur in the 3×3 convolutions (15 layers), the only layers where TensorRT selects Winograd kernels. In all other layers, the two engines give the same outcomes.

\emph{Takeaway: the same weights on the same GPU can be twice as vulnerable depending on the convolution algorithm the runtime selects; for ResNet-18, the Winograd kernels are responsible for the doubling.}

\begin{table}[t]
\caption{Severe-fault rate (\%) of 1-bit memory-mode faults: CPU vs.\ GPU precisions}
\label{tab:gpu}
\centering
\footnotesize
\begin{tabular}{@{}lccccc@{}}
\toprule
 & CPU & \multicolumn{4}{c}{GPU (TensorRT)} \\
\cmidrule(l){3-6}
 & FP32 & FP32 & TF32 & FP16 & FP32, no Winograd \\
\midrule
MobileNetV2 & 1.55 & 1.75 & 1.35 & 3.12 & 1.75$^{\mathrm{a}}$ \\
ResNet-18   & 1.25 & 2.68 & 2.63 & 2.65 & 1.30 \\
\bottomrule
\multicolumn{6}{@{}l}{$^{\mathrm{a}}$MobileNetV2 has no Winograd kernels; the rebuilt engine serves as a control.} \\
\end{tabular}
\end{table}

\subsection{Quantizers: Toolchain and Accelerator}\label{subsec:res-quantizers}

Given our hardware platforms' setup, the INT8 version of our models runs through TFLite on the CPU, TensorRT on the GPU, and
the Hailo Dataflow Compiler on the Hailo-8. Hence, experimenting across these platforms allows us to see if this number format behaves the same under their different quantization toolchains.

As in Table \ref{tab:quant}, the difference is evident, and it lies in the biases. TFLite stores INT8
biases as 32-bit integers, and 15.6\% of 1-bit bias faults in MobileNetV2 are
severe; TensorRT stores them as 32-bit floats, and only 2.68\% are severe. In
tensor mode the gap is 29.3\% vs.\ 7.28\% for MobileNetV2 and 32.8\% vs.\
3.62\% for ResNet-18. As a result, the CPU finding that INT8 has a higher severe-fault rate than FP32 per tensor (Section~\ref{subsec:results-CPU-baseline}) reverses on the GPU: 4.2\% vs.\ 4.9\% for MobileNetV2 and 1.8\% vs.\ 2.8\% for ResNet-18. Weight faults, in contrast,
behave similarly on both toolchains (1.43\% vs.\ 1.17\% in tensor mode for
MobileNetV2).
This follows from Section~\ref{subsec:results-CPU-baseline}: a flip of an FP32 bias pushes the pre-activation out of range mainly when it hits the top exponent bit, whereas for an INT32 bias, a small integer in a 32-bit word, a flip of any bit from about $k^\ast$ upward does so.

The Hailo-8 amplifies weight faults in MobileNetV2: 1.10\% of 1-bit memory
faults are severe, compared with 0.10\% on the CPU, and 4.53\% vs.\ 1.43\% in
tensor mode. 

\begin{figure}
    \centering
    \includegraphics[width=1\linewidth]{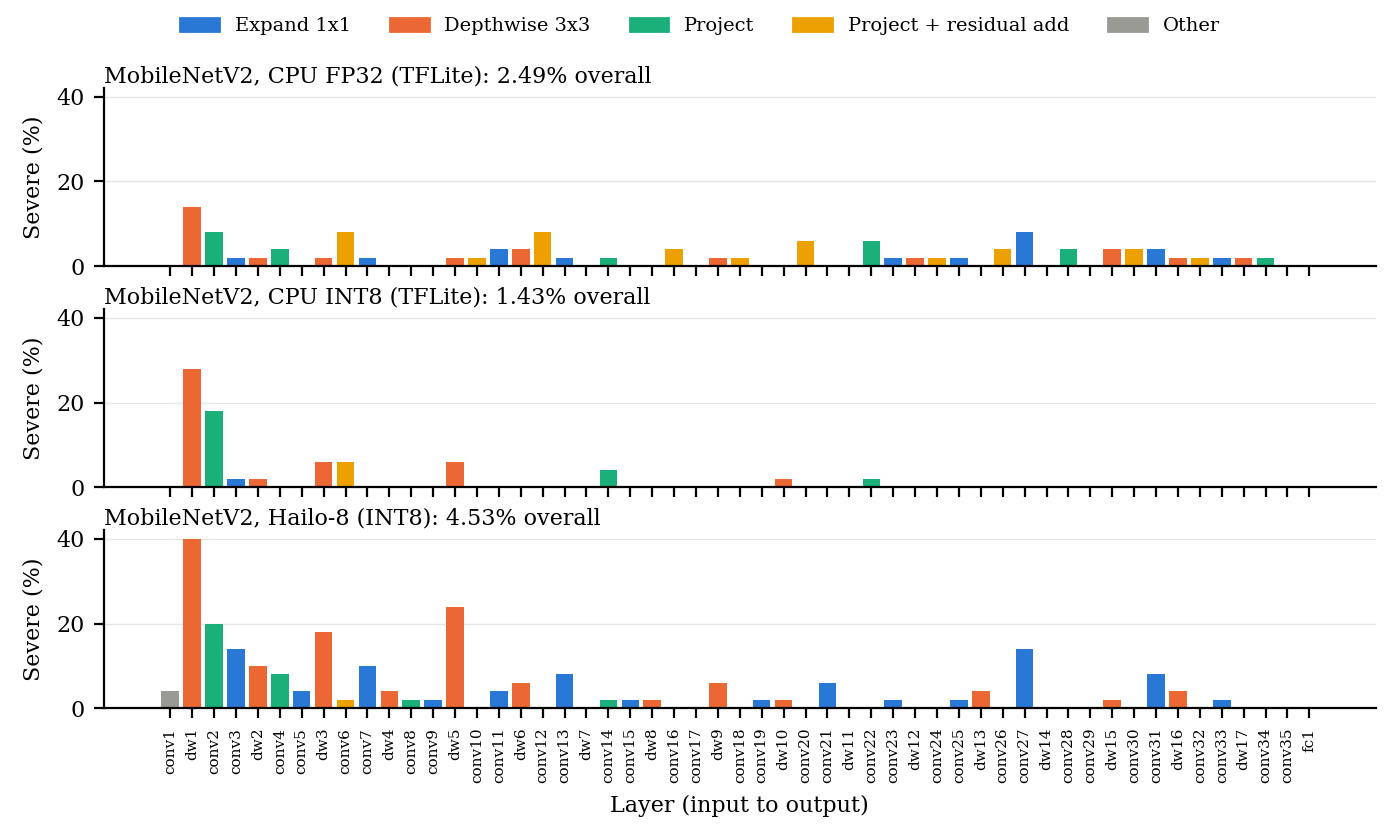}
    \caption{Severe-fault rate of 1-bit weight faults per layer of MobileNetV2 (tensor mode, 50 faults per layer), colored by layer role.}
    \label{fig:mbv2_layers}
\end{figure}

Fig. \ref{fig:mbv2_layers} shows that on the CPU, severe faults are concentrated in the first layers. Whereas, on the Hailo-8, the depthwise and expand layers remain fragile throughout the network (7.18\% and 5.00\% severe, vs.\ 2.59\% and 0.12\% on the CPU). 

\begin{figure}
    \centering    \includegraphics[width=1\linewidth]{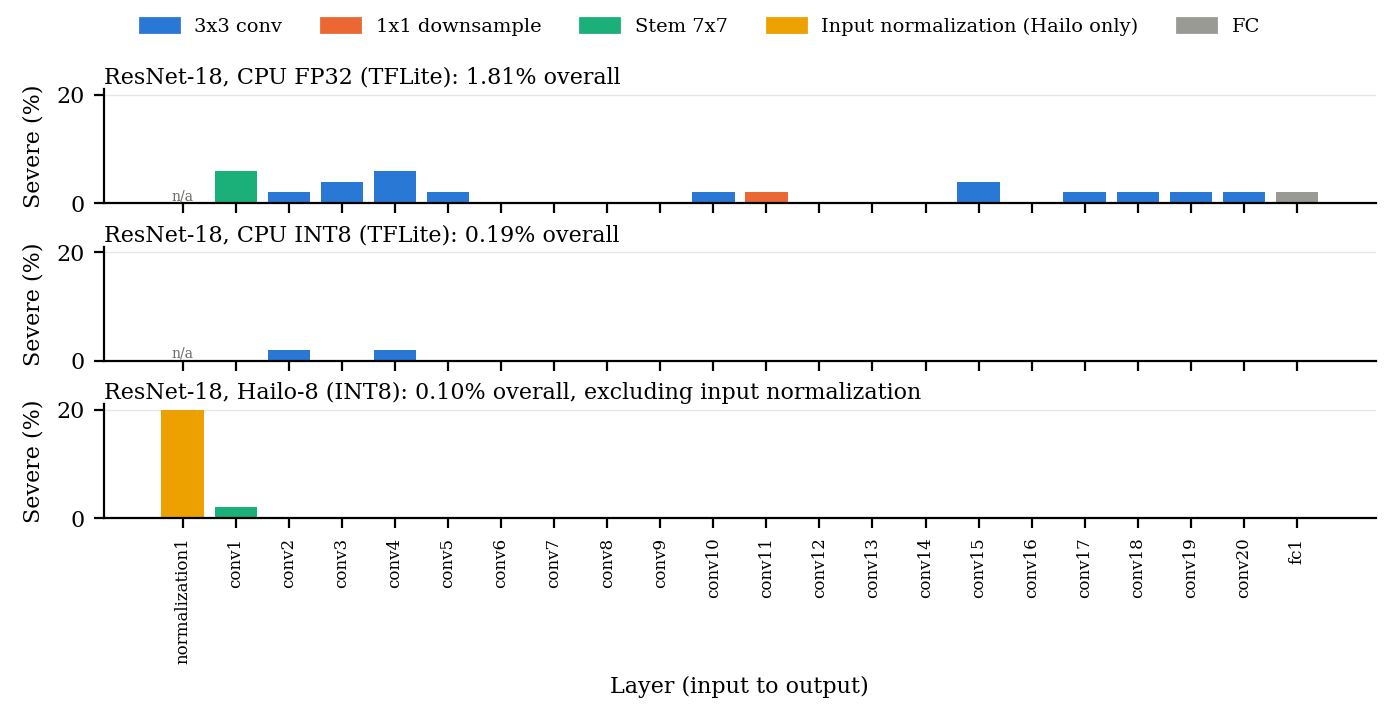}
    \caption{Severe-fault rate of 1-bit weight faults per layer of ResNet-18 (tensor mode, 50 faults per layer), colored by layer role. The input-normalization layer exists only in the Hailo-8 model.}
    \label{fig:res18_layers}
\end{figure}

ResNet-18 shows no such amplification (Fig.~\ref{fig:res18_layers}). None of its roughly 10{,}000 INT8 memory-mode weight faults on the CPU and GPU, and none of the 1{,}000 on the Hailo-8, is severe: an 8-bit weight can only move within its quantization range, and each output of its wide convolutions sums many weights. In tensor mode, apart from the input-normalization layer, which exists only in the Hailo model, 0.10\% of faults are severe on the Hailo-8, vs.\ 0.19\% on the CPU. All Hailo-8 failures are silent: no fault produced a non-finite output.

\begin{table}[t]
\caption{Severe-fault rate (\%) of 1-bit INT8 faults: CPU (TFLite), GPU (TensorRT), and Hailo-8}
\label{tab:quant}
\centering
\resizebox{\columnwidth}{!}{%
\begin{tabular}{@{}llccc@{}}
\toprule
Model & Faults & CPU & GPU & Hailo-8 \\
\midrule
MobileNetV2 & Memory, weights & 0.10 & 0.03 & 1.10 \\
            & Memory, biases  & 15.6 & 2.68 & n/a$^{\mathrm{a}}$ \\
            & Tensor, weights & 1.43 & 1.17 & 4.53 \\
            & Tensor, biases  & 29.3 & 7.28 & n/a$^{\mathrm{a}}$ \\
\midrule
ResNet-18   & Memory, weights & 0.00 & 0.00 & 0.00 \\
            & Memory, biases  & 18.8$^{\mathrm{c}}$ & 0.00$^{\mathrm{c}}$ & n/a$^{\mathrm{a}}$ \\
            & Tensor, weights & 0.19 & 0.00 & 0.10$^{\mathrm{b}}$ \\
            & Tensor, biases  & 32.8 & 3.62 & n/a$^{\mathrm{a}}$ \\
\bottomrule
\multicolumn{5}{@{}l}{$^{\mathrm{a}}$Biases cannot be injected on the Hailo-8.} \\
\multicolumn{5}{@{}l}{$^{\mathrm{b}}$Excluding the input-normalization layer, which exists only in the Hailo-8 model} \\
\multicolumn{5}{@{}l}{$^{\mathrm{c}}$Only 16 (CPU) and 21 (GPU) bias faults.} \\
\end{tabular}}
\end{table}

\begin{table}[!t]
\caption{Severe-fault rate (\%) of 1-bit faults at different severity thresholds (A / B)}
\label{tab:threshold}
\centering
\footnotesize
\setlength{\tabcolsep}{3pt}
\resizebox{\columnwidth}{!}{%
\begin{tabular}{@{}lccccc@{}}
\toprule
Comparison (A / B) & $>$1 & $>$2 & $>$5 & $>$10 & $>$20 \\
\midrule
MBv2 CPU mem.: FP32/INT8   & 2.41/9.47 & 1.98/1.69 & 1.55/0.60 & 1.37/0.44 & 1.13/0.33 \\
MBv2 CPU ten.: INT8/FP32   & 37.1/7.21 & 20.1/6.06 & 15.4/4.77 & 13.4/4.25 & 10.8/3.66 \\
R18 FP32 mem.: GPU/CPU     & 2.73/1.27 & 2.70/1.25 & 2.68/1.25 & 2.63/1.24 & 2.45/1.24 \\
MBv2 INT8 w.: Hailo/CPU    & 10.0/8.52 & 3.50/1.03 & 1.10/0.10 & 0.40/0.02 & 0.10/0.01 \\
\bottomrule
\multicolumn{6}{@{}l}{\scriptsize Thresholds in percentage points.}\\
\multicolumn{6}{@{}l}{\scriptsize MBv2 is MobileNetV2, R18 is ResNet-18.}\\
\multicolumn{6}{@{}l}{\scriptsize mem./ten. = memory/tensor mode; w. = weights.}\\
\end{tabular}}
\end{table}

\emph{Takeaway: ``INT8'' is not one deployment choice. How the toolchain stores biases and quantizes weights changes the outcome more than the format itself,
and an accelerator can amplify faults for one architecture but not another.}

\subsection{Threshold Sensitivity}\label{subsec:res-threshold}
Last, we check whether our conclusions depend on the 5-point threshold. In Table \ref{tab:threshold}, we repeat four key comparisons at thresholds from 1 to 20 points.

For every threshold from 2 to 20 points, all orderings reported above are unchanged. First, FP32 is more vulnerable than INT8 per stored bit. Second, INT8 is more vulnerable than FP32 per tensor. Third, the GPU is more vulnerable than the CPU for ResNet-18. Fourth, 
the Hailo-8 is more vulnerable than the CPU for MobileNetV2. 

Only at 1 point do some orderings invert. This threshold lies below the resolution of our evaluation set, where one misclassified image in the smallest class changes macro accuracy by 3.1 points (Section \ref{subsec:metrics}), so it mostly counts single-image changes. INT8 faults produce many such small changes, while FP32 faults are mostly harmless or catastrophic: FP32 severe-fault rates change little between 2 and 20 points.

\emph{Takeaway: the conclusions do not depend on the choice of threshold, as
long as the threshold is above the single-image resolution of the evaluation
set.}

\section{Discussion}\label{sec:discussion}
Our results show that dependability is decided not only by the model, but by how it is deployed and how it is evaluated; we discuss the implications of each.

\subsection{Implications from the fault-injection methodology}
The sampling mode should always be reported in such studies, since tensor mode answers which tensors are fragile, whereas memory mode answers how likely a random upset is to be severe. Since the two can reverse a conclusion (FP32 vs.\ INT8, Section~\ref{subsec:results-CPU-baseline}), and Eq. \ref{eq:cov} converts one into the other, this reconciles prior studies that appear to disagree: per stored bit, INT8 is more robust~\cite{litrev:breier2026}, while per tensor its 32-bit biases dominate~\cite{litrev:GUTIERREZZABALLA2024103242}. 
Similarly, the severity threshold should lie above the resolution of the evaluation set (Section~\ref{subsec:res-threshold}), and cross-platform comparisons should replay identical faults. In this way, differences come from the platform rather than from sampling noise.

As the results show, the instruction set did not affect the outcome, as with different vector widths, all 6,218 replayed faults produced identical predictions on x86 and ARM CPUs. This is expected because INT8 sums are exact integers, so their order cannot change them, and in FP32, reordering changes only the last bits of a sum, far less than a severe fault does. Note that the result holds for CPUs running the same kernel library at the same precision, as we did not test processors that accumulate at a different precision.

Thus, within these limits, one can benefit from fast servers to test on them, and then deploy on an edge board.

\subsection{Practical takeaways for deploying dependable AI}

\textit{Protect INT8 biases first.}
Biases are only 3.0\% (MobileNetV2) and 0.17\% (ResNet-18) of the stored INT8 bits, yet they cause most INT8 severe faults, and they are few and predictable. Moreover, $k^*$ (Eq.~\ref{eq:kstar}) identifies the dangerous bits from the model file alone, without fault injection. In FP32, the main risk is the top exponent bit (bit~30).
Additionally, model structure also matters. When a ReLU follows a layer, it sets a channel pushed downward to zero, so only upward bias flips are dangerous (at most 3\% of downward flips are severe), whereas in layers with no ReLU after them, such as MobileNetV2's linear bottlenecks, 99.5\% of downward flips are severe as well.

\textit{The kernel algorithm and toolchain are dependability choices.}
Winograd kernels are selected silently by TensorRT. Based on the results, these kernels double ResNet-18's severe-fault rate, even though the weights and the GPU are the same. In addition, the same INT8 MobileNetV2 has 15.6\% severe bias faults when TFLite stores its biases as 32-bit integers, but only 2.68\% when TensorRT stores them as 32-bit floats.

\textit{Accelerators are not neutral.} The Hailo-8 increases MobileNetV2's weight-fault rate by up to tenfold, but not ResNet-18's. This mainly occurs in depthwise and expand layers. Moreover, since faults are injected into the stored weights before inference on every platform, the difference does not come from where or when weights are corrupted; it comes from the Hailo quantizer's weight values, from how the chip computes and rescales its sums, or both, which we cannot separate because the chip's arithmetic is not accessible.

\textit{A campaign is valid only for the deployed artifact.} Rebuilding an engine can select different kernels, and a new toolchain version can change quantization. Deployments should pin toolchain versions (here TFLite 2.15.1, TensorRT 10.0.1, Hailo DFC 3.33) and kernel choices, and repeat the campaign when they change. 
Because each application combines its own model, toolchain, and hardware, its fault behavior cannot be borrowed from another deployment; it must be measured for that combination.

\section{Conclusion and Future Work}\label{sec:conclusion}
As discussed in Section \ref{sec:litrev}, a fair body of prior work attempts to understand what faults do to a neural net. However, for the most part, this earlier work focused on particular platforms or models, and not on more general questions. 
Although we study only two CNNs on the same dataset, with faults injected into stored parameters rather than in activations or computations, or being dynamically generated, this paper attempts to be more general by developing both a set of metrics and methodology, especially the two sampling modes, the severe-fault rate with a 5-point threshold, and k* as an important design factor. We then apply those metrics and methodology to multiple different configurations and look for common results. 
Injecting into each platform's deployed format and replaying identical faults made platforms directly comparable. 

Although additional systems and applications can, and should be, tested, it is clear that a neural network's dependability is decided not only by the model, but by how it is deployed and how it is evaluated.  Different layer types clearly have different fault susceptibilities. Bias values, especially in INT8, are particularly sensitive to faults, and thus how a toolchain stores those biases changes their sensitivity for the same model. Injecting bit flips into systems with significantly different ISAs does not change fault outcomes, but the use of Winograd kernels does have an effect.  Moreover, sampling per tensor or per stored bit reverses the FP32 vs. INT8 conclusion, and our model explains why. In addition, NPUs with unusual architectures, such as the Hailo-8, quantize and compile a model into their own on-chip program, through which biases could not even be injected, and can give significantly different results. We plan on more extensive testing in the future, particularly of alternative NPUs, and on using our results to drive creative ways to increase system dependability.

\section*{AI Tool Usage}
We used Claude (Anthropic) to extend and debug any errors in our existing fault-injection code (GPU, Raspberry Pi, and Hailo-8), but not as a plug-in in our development environment. 
We also used it to help with the plotting scripts for enhanced figures and tables, to revise the wording of parts of the text in Sections \ref{sec:methodology} and \ref{sec:results}, and to improve readability of Section \ref{sec:discussion}.
The authors designed the study and the core fault-injection code, ran all experiments, and verified all code and text. 
All reported numbers come from the authors' runs; no data in this paper is AI-generated or simulated. The authors take full responsibility for the content.

\bibliographystyle{IEEEtran}
\bibliography{references}

\end{document}